\documentclass[letterpaper, 10 pt, conference]{ieeeconf}  % Comment this line out if you need a4paper

\IEEEoverridecommandlockouts                              % This command is only needed if 
\usepackage{amsmath} % assumes amsmath package installed

\usepackage{newtxtext}
\usepackage{booktabs}
\usepackage{graphicx}
\usepackage{algorithm}
\usepackage{algpseudocode}
\usepackage[table]{xcolor}
\newcommand{\borrowed}[1]{\textcolor{gray!100}{#1}}

\makeatletter
\let\NAT@parse\undefined
\makeatother  %https://tex.stackexchange.com/questions/160109/citations-not-linking-to-bibliography
\usepackage{url}
\usepackage{cite}
\usepackage{hyperref}

\title{\LARGE \bf
IRL4IDM: Inverse Reinforcement Learning for Inverse Dynamics Model in Video Generative Robot Planner
}

\author{%
  Lei Huang\textsuperscript{1}\thanks{Correspondence to \texttt{lh2921@columbia.edu}} \quad 
  Zihan Zhu\textsuperscript{2} \quad
  Tong Ren\textsuperscript{1} \quad
  Zhengbo Zou\textsuperscript{1} \\
  \textsuperscript{1}Columbia University \quad
  \textsuperscript{2}Universit\'e de Montr\'eal \& Mila \\
}

\begin{document}

\maketitle
\thispagestyle{empty}
\pagestyle{empty}

%%%%%%%%%%%%%%%%%%%%%%%%%%%%%%%%%%%%%%%%%%%%%%%%%%%%%%%%%%%%%%%%%%%%%%%%%%%%%%%%
\begin{abstract}

Video generation models are emerging as scalable robot planners that can be pretrained on internet-scale video data to capture broad physical priors. However, the inverse dynamics that grounds the generated videos to executable robot actions remains challenging. Current works approach this by supervised learning on demonstrations with action labels, intermediate representations like optical flow and depth as a bridge, or random exploration with hindsight relabeling to learn goal-conditioned policies online. However, despite being complemented with heuristic design, such as grasp contact point and object-gripper distances, for grasping primitive, they still struggle with fine-grained behaviors. In this work, we propose \textbf{IRL4IDM}, which uses inverse reinforcement learning to learn an inverse dynamics model from video demonstrations that are originally used to train or finetune video generation models, \emph{without relying on any action labels or heuristic design for robot behaviors}. We first learn a dense reward function from videos using temporal alignment. Then, we learn the inverse dynamics model by sampling pseudo-subgoals from video demonstrations and training a goal-conditioned policy with learned rewards using online reinforcement learning. Finally, we substitute sampled pseudo-subgoals with model-generated videos for finetuning to bridge the domain shift between pseudo-subgoals and synthesized subgoals. We demonstrate the efficacy of our approach in robot manipulation benchmarks, including 5 tasks in Meta-World and 4 tasks in LIBERO, substantially improving the success rates especially for precise manipulation. Please check our website for videos, code, and data: \url{https://leihhhuang.github.io/irl4idm/}.

\end{abstract}

%%%%%%%%%%%%%%%%%%%%%%%%%%%%%%%%%%%%%%%%%%%%%%%%%%%%%%%%%%%%%%%%%%%%%%%%%%%%%%%%

\section{Introduction}
\label{sec:intro}

Robots have acquired diverse skills from high-quality demonstrations with action labels under the behavioral cloning (BC) paradigm \cite{Chi2025, Zhao-RSS-23, lbmtri2025}. Despite recent progress in scaling robot data collection through teleoperation systems, including affordable and portable interfaces \cite{Young2021, Shafiullah2023, Chi2024, Wu2024, Wang2024} and virtual reality (VR) platforms \cite{Zhang2018, Walke2023, Khazatsky2024, Iyer2025}, collecting robot trajectories remains labor-intensive and time-consuming. As a result, robot learning still faces a substantial ``100,000-year data gap’’ \cite{Goldberg2025} relative to the scale of data used to train large language models (LLMs) \cite{Brown2020, Ouyang2022, Chowdhery2023} and vision-language models (VLMs) \cite{Radford2021, Alayrac2022, Liu2023}. In contrast, large video generation models \cite{Brooks2024, Girdhar2025}, trained on internet-scale videos, can capture broad physical priors from the real world, including semantics and dynamics, and have recently emerged as promising embodiment- and task-agnostic planners operating in a universal visual representation space \cite{Yang2024}.

\begin{figure}[t]
  \centering
  \includegraphics[width=\linewidth]{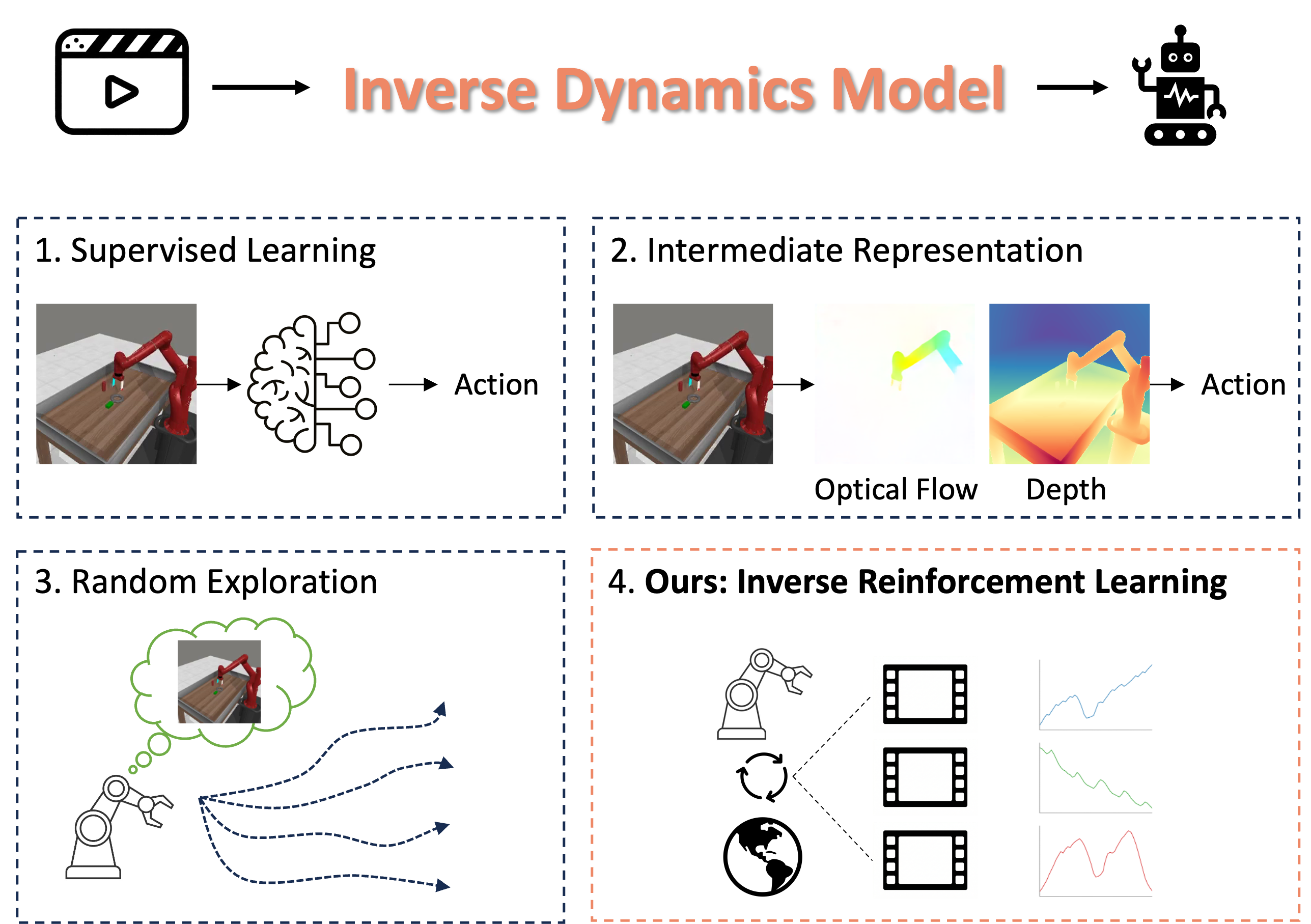}
   \vspace{-20pt}
   \caption{Different inverse dynamics that ground video to robot actions.}
   \label{fig:teaser}
   \vspace{-20pt}
\end{figure}

However, generated videos alone do not specify executable robot actions. Bridging visual predictions and current observations to control commands remains a central challenge. Existing approaches for grounding videos to actions broadly fall into two categories: (i) methods that use a video generation model as the backbone and finetune an appended action head end-to-end with BC for action prediction \cite{Li2025, liang2025video, Hu2025a, Bharadhwaj2025a, Routray2026}, and (ii) methods that explicitly learn inverse dynamics to map from predicted visual goals and current observations to actions \cite{du2023learning, Du2024, Black2024, Ko2024, Luo2025}. Our work belongs to the second category, with the goal of learning a robust inverse dynamics model from video data without action labels.

Most prior approaches learn an inverse dynamics model through supervised learning on demonstrations annotated with actions \cite{du2023learning, Du2024, Black2024}, which fundamentally limits scalability because collecting labeled robot trajectories is expensive. More recent works attempt to remove this dependence on action-labeled data \cite{Ko2024, Luo2025, patel2025robotic, li2025novaflow}. For example, \cite{Ko2024} and \cite{patel2025robotic} infer actions from synthesized videos by estimating rigid object transformations through intermediate representations such as optical flow and depth, and then solving for actions that realize those transformations. However, errors in flow and depth estimation can lead to inaccurate transformation estimates and poor execution. Their follow-up work \cite{Luo2025} learns a goal-conditioned inverse dynamics policy online by using intermediate synthesized frames as visual goals, while relying on random exploration at the beginning and periodically during training to populate the replay buffer. Although these methods achieve strong performance on several manipulation tasks, they degrade substantially on fine-grained skills, such as assembly and hammer in Meta-World \cite{Yu2020}, and still depend on handcrafted grasping heuristics, including contact-point sampling \cite{Ko2024} and distance-triggered grasp primitives \cite{Luo2025}. Such design choices make it difficult to generalize these approaches to broader manipulation settings.

To address the key limitations of existing inverse dynamics approaches, we propose IRL4IDM, an inverse reinforcement learning (IRL)-based framework for learning a goal-conditioned inverse dynamics model (IDM) that maps future subgoal images synthesized by video generation models to executable robot actions \textbf{without relying on action-labeled demonstrations or handcrafted grasping heuristics}. Our method leverages the same collection of actionless videos used to train or finetune the video generation model, and uses them to train the IRL-based IDM. Specifically, we first learn a visual encoder through temporal alignment and construct a reward function based on the latent-space distance between the robot’s current visual observation and the next subgoal image. We then sample pseudo-subgoals from videos and train a goal-conditioned IDM online via reinforcement learning (RL) using the learned reward. Finally, we replace sampled pseudo-subgoals with goals synthesized by the video generation model for finetuning to further improve performance. To better position our method within this research landscape, Figure~\ref{fig:teaser} illustrates different ways of obtaining inverse dynamics for video generation-based robot planners. Our main contributions are as follows:

\begin{enumerate}
\item We propose an IRL-based framework for learning a goal-conditioned IDM that grounds video generation into robot actions, without relying on action-labeled demonstrations or handcrafted grasping heuristics.
\item We introduce a simple yet effective pseudo-subgoal strategy for efficient online training of the IRL-based IDM, along with the finetuning step that replaces pseudo-subgoals with synthesized subgoals from video generation models to further improve performance.
\item We demonstrate the effectiveness of our approach on 5 Meta-World tasks, including 2 tasks on which prior methods struggle, and 4 LIBERO tasks, and further validate our design through ablation studies.
\end{enumerate}

\section{Related Work}
\label{sec:relatedwork} 

\subsection{Video Generation Model for Imitation Learning} 
Building on recent advances in video generation conditioned on text and/or images \cite{ho2022imagen, blattmann2023align, blattmann2023stable, Ko2024, Yang2025, Girdhar2025}, video generation models have emerged as a promising foundation for robot planning, motivated by the success of LLMs and VLMs \cite{Yang2024}. A growing line of work leverages video generation models as high-capacity backbones for direct robot control \cite{Li2025, liang2025video, Hu2025a, Bharadhwaj2025a, Routray2026}, as these models may capture rich spatial and temporal representations \cite{Luo2023}. 

Representative approaches \cite{liang2025video, Hu2025a, Bharadhwaj2025a} first pretrain a video generation model on large-scale video data to learn predictive visual representations, and then attach an action head to the latent space to predict robot actions for imitation learning. Another line of work adopts a more unified training paradigm. For example, Unified Video Action Models \cite{Li2025} use a dual-head architecture to jointly predict future frames and actions from a shared latent space, while Cosmos-Policy \cite{Kim2026} simultaneously predicts future frames, robot proprioception, actions, and values. Such concurrent prediction may help ground the model's learned physical priors into actionable control signals. Despite their strong empirical performance, these methods still require demonstrations with ground-truth action labels for training or finetuning. In contrast, our approach grounds videos to actions through an explicit goal-conditioned IDM, while leaving the video generation model unchanged and avoiding any reliance on demonstrations with action labels.

%-------------------------------------------------------------------------
\subsection{Inverse Dynamics for Video-Based Robot Planner} 
Video generation models can serve as visual robot planners, but they still require an explicit inverse dynamics model (IDM) to map synthesized videos to executable robot actions \cite{du2023learning, Du2024, Ko2024, Luo2025}. A straightforward approach is to train the IDM through supervised learning \cite{du2023learning, Du2024}, but this paradigm is fundamentally limited by the need for demonstrations with action labels. 

An alternative line of work predicts intermediate representations, such as optical flow and depth \cite{Ko2024, patel2025robotic}, from synthesized videos, then estimates object transformations and maps them to robot actions that can realize those transformations. However, this approach can suffer from compounding errors introduced by imperfect intermediate predictions. To address this issue, the follow-up work \cite{Luo2025} directly learns a goal-conditioned policy as the IDM through online random exploration, thereby avoiding explicit intermediate representation prediction. Nevertheless, such random exploration is inherently sample-inefficient and often fails to reach task stages that require precise action sequences. 

Another important limitation shared by \cite{Ko2024} and \cite{Luo2025}, which motivates our IRL4IDM framework, is their reliance on \emph{handcrafted heuristics for grasping primitives}, such as object grasp-point sampling and distance-triggered grasp behaviors. These manually designed behaviors hinder generalization to broader manipulation tasks. Moreover, despite these additional heuristics, prior methods still struggle on tasks that demand high precision. In contrast, our approach learns an IDM for video-based robot planning directly from video demonstrations, \textbf{without handcrafted robot behaviors or heuristics}. More importantly, it \textbf{remains effective on challenging tasks on which prior methods struggle}.

%-------------------------------------------------------------------------
\subsection{Inverse Reinforcement Learning with Unlabeled Videos} 
IRL aims to recover a reward function from demonstrations, which can then be used for standard RL \cite{Ng2000, Abbeel2004}. A number of prior works \cite{sermanet2018time, Singh2019, ChenA21, zakka2021xirl, Kumar2023, Ma2023, Escontrela2023, Huang2025} learn reward functions from video demonstrations without action labels. A common paradigm is to first train a visual encoder through self-supervised learning, and then define a reward function based on the distance in the learned embedding space between the agent's current visual observation and a goal image. 

\begin{figure*}[t]
  \centering
  \includegraphics[width=\linewidth]{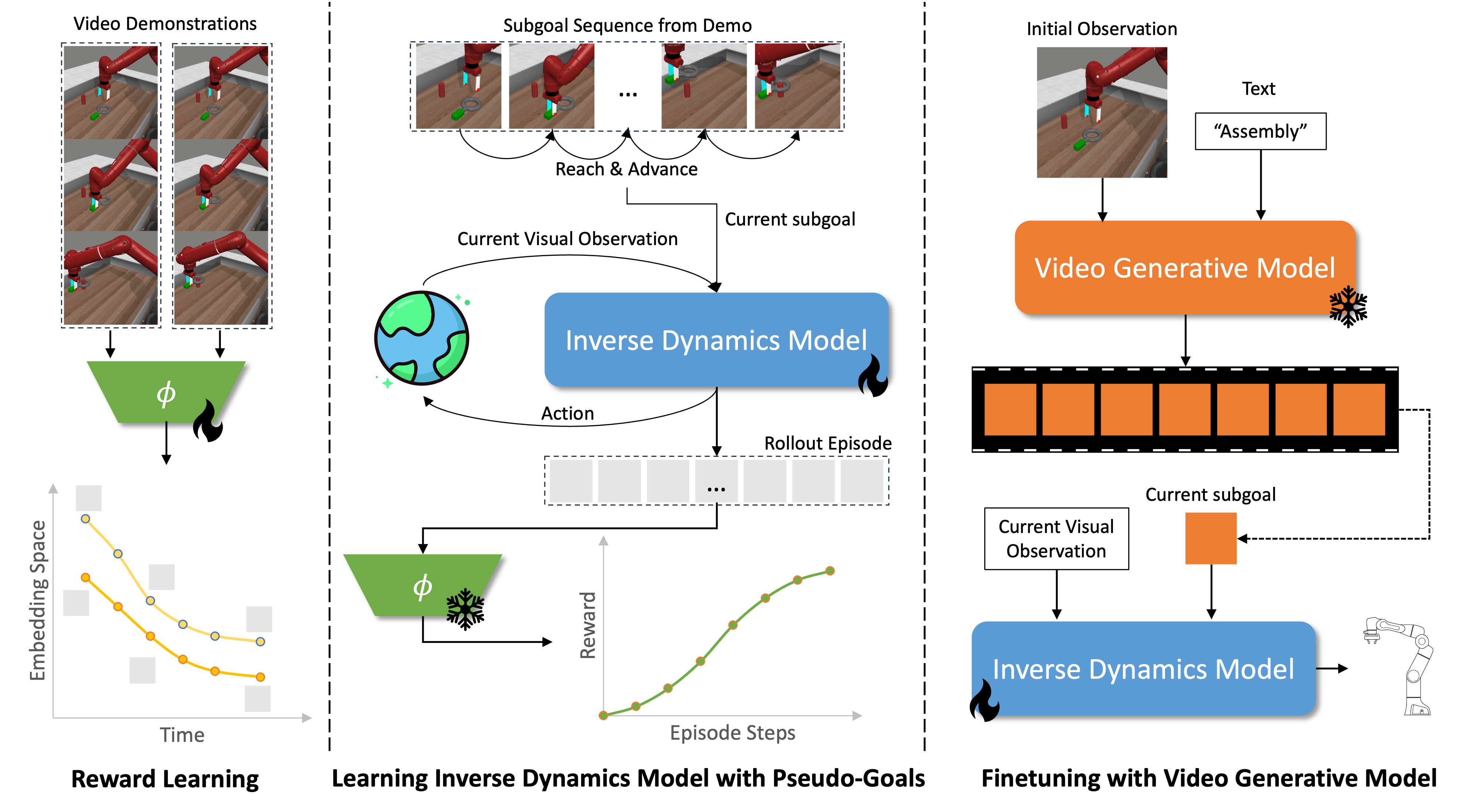}
   \caption{\textbf{Overall framework of IRL4IDM:} (1) Pretraining encoder on unlabeled videos using temporal cycle-consistency learning to build dense reward function with progressive milestone bonus; (2) Learning goal-conditioned inverse dynamics model using reinforcement learning with learned rewards and sequence of pseudo-subgoals sampled from the same video dataset; (3) Finetuning the inverse dynamics model with sequence of subgoals from video generative model to close the domain shift between sampled and generated goal sequences.}
   \label{fig:method}
   \vspace{-12pt}
\end{figure*}

Our method builds on XIRL \cite{zakka2021xirl}, which is particularly well suited to our setting because it learns reward functions from videos of varying lengths. Unlike XIRL that computes rewards using only the final goal embedding, we uniformly sample intermediate subgoal embeddings \cite{Zhang2024, Chen2026} from videos and define milestone-based rewards. We use the learned reward to train a goal-conditioned IDM. Empirically, when combined with video generation models, our IRL-based IDM \textbf{substantially outperforms prior approaches on tasks where they struggle the most}.

\section{Methodology}
\label{sec:method} 

Our objective is to learn a goal-conditioned IDM for a video generation-based robot planner using IRL from video demonstrations without action labels. Our approach consists of three stages. First, we use the same set of video demonstrations to train a visual encoder and to train or finetune a video generation model (\ref{sec:stage1}). Second, we sample frames from videos as conditioning subgoals and use the learned reward for RL (\ref{sec:stage2}) to train the IDM conditioned on these pseudo-subgoals. Finally, we replace pseudo-subgoals with synthesized subgoals from the video generation model and further finetune the IDM to bridge the domain shift (\ref{sec:stage3}). The overall framework is illustrated in Figure~\ref{fig:method}.

\subsection{Reward Learning via Temporal Alignment}
\label{sec:stage1}

In this stage, we learn a reward function from action-free video demonstrations. Suppose we are given a dataset $D=\bigcup_{k=1}^{K} V_k$
of task demonstrations, where each video $V_k=\{I_1^k, I_2^k, \dots, I_{l_k}^k\}$ is a sequence of image frames, and $l_k$ denotes its length. We first pretrain a visual encoder $\varphi$ using temporal cycle-consistency learning (TCC) \cite{Dwibedi2019}. The learned encoder is then used to define a reward function for training a goal-conditioned IDM $\pi_{\phi}(\cdot \mid s, g)$ with RL.

Specifically, given two videos $U, V \sim D$ sampled from the dataset, the encoder produces the embedding sequences $\varphi(U)=\{u_1, u_2, \dots, u_{l_U}\}$ and $\varphi(V)=\{v_1, v_2, \dots, v_{l_V}\}$. 
We randomly select an embedding $u_i \in \varphi(U)$ and compute its soft nearest neighbor $\tilde{v}$ in $\varphi(V)$. This is done by measuring the similarity between $u_i$ and each embedding in $\varphi(V)$, followed by a similarity-weighted sum over $\varphi(V)$:
\begin{equation}
    \label{eq:tcc1}
    \widetilde{v}=\sum_j^{l_V}\alpha_{j}v_{j}, \text{ where } \alpha_{j}=\frac{{e}^{-||u_i-v_j||^2}}{\sum_k^{l_V}{e}^{-||u_i-v_k||^2}}.
\end{equation}
We then complete the cycle by mapping $\tilde{v}$ back to the embedding sequence $\varphi(U)$ and estimating the index of its soft nearest neighbor:
\begin{equation}
    \label{eq:tcc2}
    \widetilde{\mu}=\sum_k^{l_U}\beta_{k}k, \text{ where } \beta_k=\frac{{e}^{-||\widetilde{v}-u_k||^2}}{\sum_j^{l_U}{e}^{-||\widetilde{v}-u_j||^2}}.
\end{equation}Let $i$ denote the index of the original embedding $u_i$. The alignment loss is defined by the squared distance between the estimated index $\tilde{\mu}$ and the original index $i$, i.e., $(\tilde{\mu}-i)^2$. Following \cite{Dwibedi2019}, we additionally include the variance term $\sigma^2=\sum_{k=1}^{l_U}\beta_k (k-\tilde{\mu})^2$ as a regularizer to encourage sharper and less dispersed correspondences. The final temporal alignment objective is therefore $L_{\mathrm{tcc}}=\frac{(i-\tilde{\mu})^2}{\sigma^2} + \lambda \log \sigma,$ where $\lambda$ is a constant weighting coefficient.

Using the same set of videos $D$, we then train or finetune a conditional video diffusion model $f_\theta(v_0, c)$ that takes an initial frame $v_0$ and a text description $c$ as conditioning, and predicts a sequence of future frames $(g_1,\ldots,g_m)$. Following AVDC~\cite{Ko2024}, we adopt a U-Net backbone~\cite{ronneberger2015u} for computational efficiency. Specifically, $f_\theta$ models the conditional distribution $p(g_{1:m}\mid v_0,c)$ through a denoising network $\epsilon_\theta$ trained with a Gaussian noise schedule $\beta_t$:
\begin{equation}
    \mathcal{L}_{\mathrm{MSE}}
    =
    \left\lVert
    \epsilon
    -
    \epsilon_\theta\!\left(
    \sqrt{1-\beta_t}\,g_{1:m} + \sqrt{\beta_t}\,\epsilon,\; t \mid v_0, c
    \right)
    \right\rVert^2,
\end{equation}
where $\epsilon \sim \mathcal{N}(0,\mathbf{I})$, $t$ is a randomly sampled diffusion step.

\subsection{Inverse Dynamics Model via Goal-Conditioned Inverse Reinforcement Learning}
\label{sec:stage2}
In this step, we train a goal-conditioned IDM via online RL using the learned dense reward defined in the latent space of the pretrained visual encoder $\varphi$. 

To build the learned reward function, we first construct a canonical set of subgoal references by uniformly subsampling each demonstration video into $(g_0^k,g_1^k,\ldots,g_m^k)$, where $g_i^k$ denotes the $i$-th subsampled frame from the $k$-th video and $g_0^k$ is the initial frame. For each subgoal index $i\in\{1,\ldots,m\}$, we compute an averaged subgoal embedding $\bar{g}_i = \frac{1}{K}\sum_{k=1}^{K}\varphi(g_i^k)$, yielding $(\bar{g}_1,\ldots,\bar{g}_m)$. Given the next observation $s_{t+1}$ and the currently active subgoal index $i$, we define the embedding-space distance $d=\|\varphi(s_{t+1})-\bar g_i\|_2$ and shape the reward as a weighted combination of (i) a distance term $d$, (ii) a subgoal completion bonus when $d<\delta$, and (iii) a sparse environment success signal~\cite{Luo2024a, Huang2024}. The overall reward function is shown in line~\ref{line:reward_func} of Algorithm~\ref{alg:irl4idm}. 

Our training procedure for learning an IDM for video generation-based robot planning (Algorithm~\ref{alg:irl4idm}) is built on Soft Actor-Critic (SAC)~\cite{haarnoja2018}, but it can be readily adapted to other online RL algorithms. At the beginning of each episode, we randomly sample a demonstration video and uniformly subsample it to form a pseudo-subgoal sequence $\tau_{\text{goal}}=(g_1,\ldots,g_m)$, where $g_0$ is the initial frame and is excluded from the active subgoal list. During interaction, the goal-conditioned policy $\pi_\phi(\cdot \mid s_t,g_i)$ selects an action based on the current observation $s_t$ and the active pseudo-subgoal $g_i$. After executing the action, we compute the reward $r_t$ using the learned reward function above. If the embedding-space distance satisfies $d<\delta$, we advance to the next pseudo-subgoal by incrementing index. This produces the transition $\bigl((s_t,g_i),\,a_t,\,r_t,\,(s_{t+1},g_j)\bigr)$, which is stored in the replay buffer. Here, $\delta$ is a fixed threshold that determines whether the current observation is sufficiently close to the active pseudo-subgoal in the latent space. 

For optimization, we follow SAC with twin Q-functions and target critics. We sample minibatches from the replay buffer to update the critic parameters $(\theta_1,\theta_2)$ by minimizing their Bellman residual losses, and update the actor parameters $\phi$ to maximize the expected soft value under the current critics. We maintain slowly updated target critics $(\bar{\theta}_1,\bar{\theta}_2)$ using exponential moving averages, which improves training stability under the learned goal-conditioned reward.

\begin{figure}[t]
\vspace{-5pt}
\begin{algorithm}[H]
  \caption{IRL4IDM (Full w/ Finetuning)}
  \label{alg:irl4idm}
  \begin{algorithmic}[1]
  \State \textbf{Require:} pretrained visual encoder $\varphi$, pretrained video generation model $f(v_0, c)$, and average subgoal embeddings in demo $(\bar{g}_1, \ldots, \bar{g}_m)$
  \State \textbf{Initialize:} actor $\phi$, twin critics $\theta_1,\theta_2$, target critics $\bar\theta_1,\bar\theta_2 \leftarrow \theta_1,\theta_2$
  % \State Initialize first moment \colorbox{green!15}{$c_0=0$}
  \For{each training episode}
    \If{$\text{success\_rate} < \Delta$}
      \State $\tau_\text{goal} \gets (g^k_1, \ldots, g^k_m)$ \Comment{{\scriptsize \colorbox{green!15}{$\text{Subgoal sampled from demo}$}}}
    \Else
      \State $\tau_\text{goal} \gets f(v_0, c)$ \Comment{{\scriptsize \colorbox{green!15}{$\text{Subgoal from video generation}$}}}
    \EndIf
    \State $i \gets 1$ \Comment{{\scriptsize Initialize subgoal index (index 0 is for $v_0$)}}
    \For{each environment step}
      \State $a_t \sim \pi_{\phi}(a_t \mid s_t, g_i)$
      \State $s_{t+1} \sim p(s_{t+1}\mid s_t,a_t)$
      \State $d \gets \varphi(s_{t+1}, \bar{g_i})$ \Comment{{\scriptsize Distance to averaged subgoal emb}}
      \State \label{line:reward_func}$r_t \gets \alpha d + \beta\,\mathbf{1}_{\{d<\delta\}} + \gamma\,\mathbf{1}_{\{\text{success}\}}$
      \State $j \gets \min\!\ \bigl(i + \mathbf{1}_{\{d < \delta\}}, m \bigr)$ \Comment{{\scriptsize Next subgoal if reach}}
      \State $\mathcal{D} \leftarrow \mathcal{D} \cup \{((s_t, g_i), a_t, r_t, (s_{t+1}, g_j))\}$
      \State $i \gets j$
    \EndFor
    \For{each gradient step}
        \State Update critics $(\theta_1,\theta_2)$ and actor $\phi$.
        \State Soft-update target critics $(\bar\theta_1,\bar\theta_2)$.
    \EndFor
  \EndFor
  \end{algorithmic}
\end{algorithm}
\vspace{-30pt}
\end{figure}

\subsection{Finetuning with Video Generation Model}
\label{sec:stage3}

During interaction, the policy $\pi_\phi(a_t \mid s_t, g_i)$ is conditioned on the current observation $s_t$ and the active subgoal $g_i$. As a result, how the subgoal sequence $\tau_{\text{goal}}$ is instantiated becomes an important design choice. We consider two ways of constructing $\tau_{\text{goal}}$. 

\textbf{(i) Model-synthesized subgoals.} We use the conditional video generator $f(v_0,c)$ to produce a sequence of future subgoals $(g_1,\ldots,g_m)$. When the generator is sufficiently accurate, these synthesized subgoals can better capture task-specific spatial details, such as object poses and contact configurations. However, running the generator online incurs additional inference cost, increases environment interaction time, and slows training~\cite{Luo2025}.

\textbf{(ii) Demonstration keyframes.} We uniformly subsample a demonstration video into $(g_0^k,g_1^k,\ldots,g_m^k)$ and use $(g_1^k,\ldots,g_m^k)$ as the subgoal sequence. This choice is computationally lightweight and enables faster training. However, these pseudo-subgoals may be visually mismatched with the agent's on-policy trajectories and may provide less precise guidance on the intermediate states the robot should reach.

In Section~\ref{sec:stage2}, we use demonstration keyframes to warm-start policy learning for efficiency. Once the policy reaches a predefined performance threshold $\Delta$, we replace the demonstration pseudo-subgoals $(g_1^k,\ldots,g_m^k)$ with model-synthesized subgoals $f(v_0,c)$ for further finetuning. This stage trades additional computation for more faithful goal conditioning, reduces the mismatch between demonstration-sampled and model-synthesized subgoal distributions, and leads to further performance gains with relatively little additional training.

\begin{table*}
  \vspace{5pt}
  \caption{We report success rates of 5 tasks in Meta-World, with each computed by rolling out 25 episodes (300 steps per episode). \borrowed{De-emphasized} results are from \cite{Luo2025}. Methods marked with $^*$ require action labels in videos. Results from original papers are included in parentheses.}
  \label{tab:expriment_metaworld}
  \centering
  \vspace{-6pt}
  \begin{tabular}{@{}lcccccc@{}}
    \toprule
    Method & door-close & door-open & faucet-open & hammer & assembly & Overall \\
    \midrule
    DP$^*$ & \borrowed{94.4\%} & \borrowed{73.6\%} & \borrowed{82.4\%} & \borrowed{7.2\%} & \borrowed{0.8\%} & \borrowed{51.7\%} \\
    GCDP$^*$ & \borrowed{96.0\%} & \borrowed{68.0\%} & \borrowed{80.0\%} & \borrowed{14.0\%} & \borrowed{5.6\%} & \borrowed{52.7\%} \\
    AVDC~\cite{Ko2024} & 40.0\% (28.0\%) & 16.0\% (30.7\%) & 52.0\% (17.3\%) & 0.0\% (0.0\%) & 8.0\% (5.3\%) & 23.2\% (16.26\%)  \\
    AVDC w/ Replan~\cite{Ko2024} & \textbf{100.0\%}(89.3\%) & 56.0\% (72.0\%) & 68.0\% (24.0\%) & 24.0\% (8.0\%) & 12.0\% (6.7\%) & 52.0\% (40.0\%)  \\
    % AVDC & 40.0\% & 16.0\% & 16.0\% & 0.0\% & 8.0\% & 16.0\%  \\
    % AVDC w/ Replan & \textbf{96.0\%} & 24.0\% & 40.0\% & 12.0\% & 4.0\% & 35.2\%  \\
    Grounding V2A~\cite{Luo2025} & 76.0\% (85.6\%) & 8.0\% (76.0\%) & 0.0\% (87.2\%) & 0.0\% (43.2\%) & 12.0\% (16.8\%) & 19.2\% (61.76\%) \\
    \midrule
    % \textbf{Ours w/o Finetune} & 84.0\% & 68.0\% & 80.0\% & 28.0\% & 52.0\% & 62.4\% \\
    \textbf{Ours}  & \textbf{96.0\%} & \textbf{92.0\%} & \textbf{96.0\%} & \colorbox{green!15}{\textbf{56.0\%}} & \colorbox{green!15}{\textbf{80.0\%}} & \textbf{84.0\%} \\
    \bottomrule
  \end{tabular}
  \vspace{-8pt}
\end{table*}

\section{Experiments}
\label{sec:experiments} 

\subsection{Experiment Setup} 
\begin{figure}[t]
  \centering
  \includegraphics[width=\linewidth]{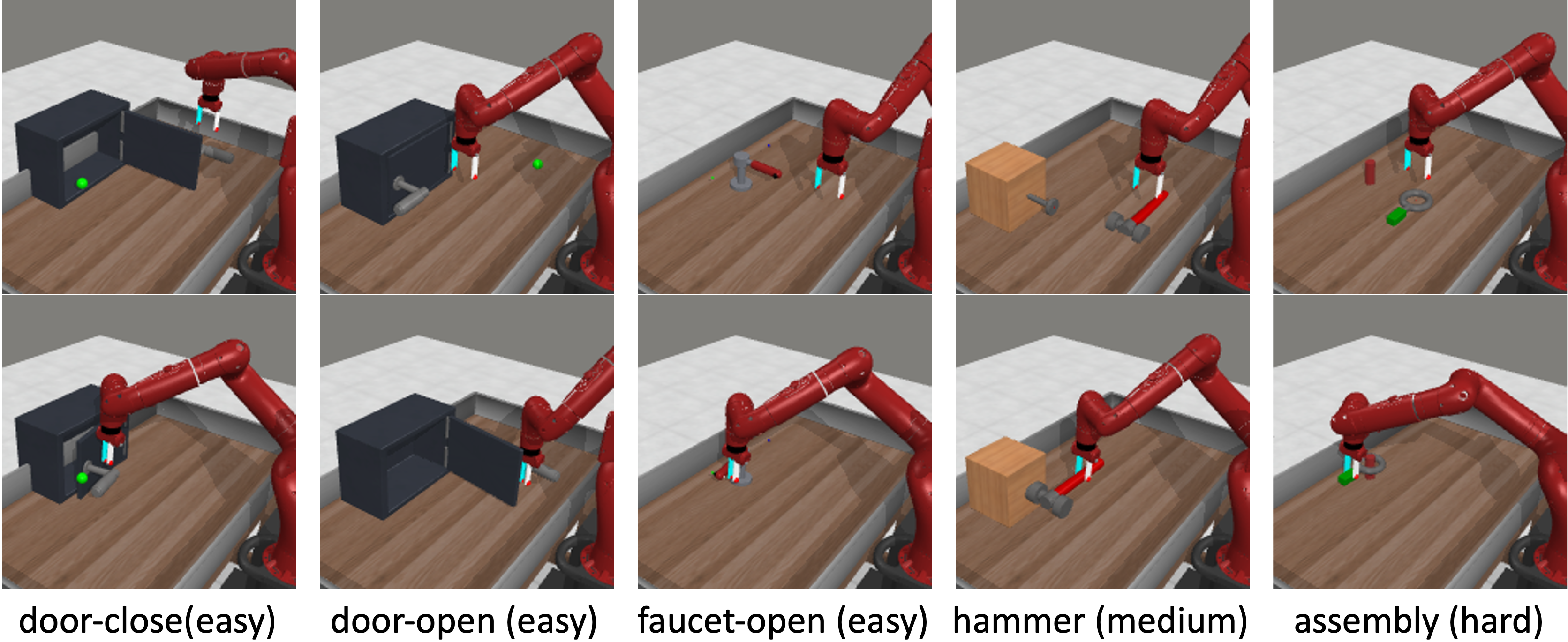}
   \vspace{-15pt}
   \caption{The 5 tasks from the Meta-World benchmark. Top row shows each task's initial state and bottom row shows each's successful final state. }
   \label{fig:mw}
\end{figure}

\begin{figure}[t]
  \centering
  \includegraphics[width=\linewidth]{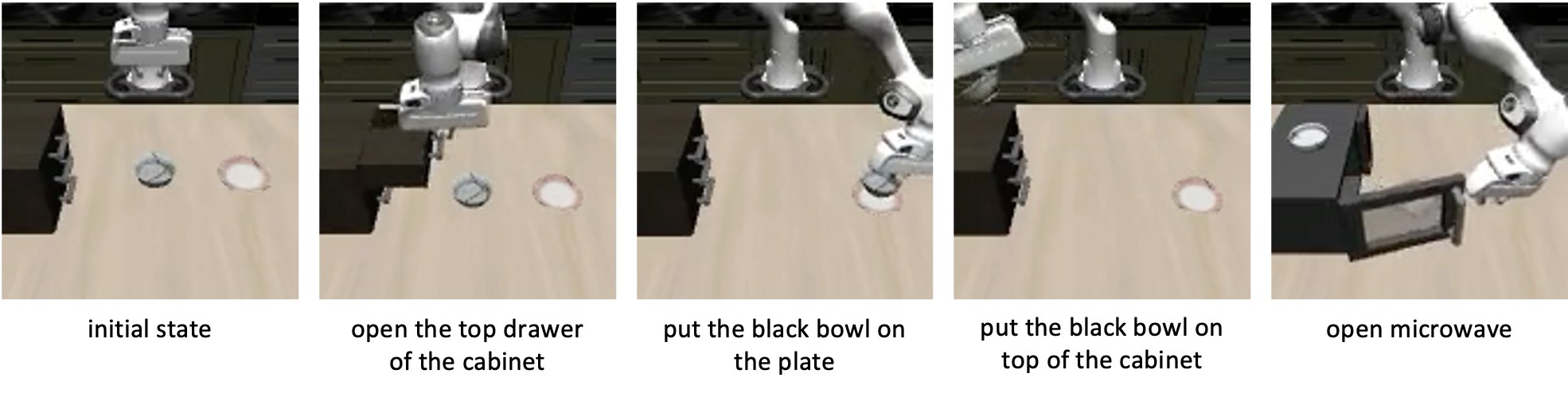}
  \vspace{-15pt}
   \caption{The 4 tasks from the LIBERO benchmark. The first 3 tasks start with the same initial state.}
   \label{fig:lb}
   \vspace{-12pt}
\end{figure}

\paragraph{Benchmarks}
We evaluate our method on tabletop manipulation tasks from two standard benchmarks: Meta-World~\cite{Yu2020} and LIBERO~\cite{liu2023libero}. In Meta-World, we consider 5 tasks: 3 that do not require explicit grasping to succeed (\textit{door-close}, \textit{door-open}, and \textit{faucet-open}) and 2 that require explicit grasping (\textit{hammer} and \textit{assembly}), as illustrated in Fig.~\ref{fig:mw}. Meta-World uses a 4-dimensional action space consisting of end-effector position deltas and the normalized gripper torque. In LIBERO, we consider 4 tasks: 2 that do not require explicit grasping (\textit{open the top drawer of the cabinet} and \textit{open the microwave}) and 2 that do (\textit{put the black bowl on the plate} and \textit{put the black bowl on top of the cabinet}), as shown in Fig.~\ref{fig:lb}. LIBERO uses a 7-dimensional action space consisting of end-effector position and orientation deltas, together with the gripper force.

% \begin{table*}
%   \caption{\textbf{LIBERO Results for Kitchen Scene 1}. We report success rates of 3 tasks in Kitchen Scene 1, each of which is computed by rolling out 25 episodes (150 steps per episode).}
%   \label{tab:expriment_libero_kitchen_scene1}
%   \centering
%   \resizebox{\linewidth}{!}{%
%   \begin{tabular}{@{}lccccc@{}}
%     \toprule
%     Method & open-microwave & open-top-drawer-of-cabinet & put-black-bowl-on-plate & put-black-bowl-on-top-of-cabinet & Overall \\
%     \midrule
%     % DP$^*$ & 0.0 & 0.0 & 0.0 & 0.0 \\
%     % GCDP$^*$ & 0.0 & 0.0 & 0.0 & 0.0 \\
%     AVDC & 0.0 & 0.0 & 0.0 & 0.0  \\
%     AVDC w/ Replan & 0.0 & 0.0 & 0.0 & 0.0  \\
%     Grounding V2A  & 20.0\% & 0.0\% & 0.0\% & 0.0 \\
%     \midrule
%     \textbf{Ours w/o Finetuning} & 80.0\% & 92.0\% & 52.0\% & 64.0\% & Lei \\
%     \textbf{Ours} & 88.0\% & \textbf{96.0\%} & \textbf{84.0\%} & 48.0\% & Lei \\
%     \bottomrule
%   \end{tabular}%
%   }
% \end{table*}

\paragraph{Baselines}
For Meta-World, we compare against both BC baselines and video-generation-based baselines. The BC baselines include Diffusion Policy (DP) and Goal-Conditioned Diffusion Policy (GCDP)~\cite{Chi2025}, which require demonstrations with ground-truth action labels. The video-generation-based baselines include AVDC~\cite{Ko2024}, which relies on intermediate representations, and Grounding Video to Action (V2A)~\cite{Luo2025}, which learns through random exploration. For LIBERO, we compare against the two video-generation-based baselines, AVDC and Grounding V2A.

We note that both AVDC and Grounding V2A depend on heuristic grasp primitives. For benchmark tasks with publicly available implementations, we use the released heuristics from the original work. For tasks where the corresponding heuristic settings are not accessible, we tune the grasp heuristics based on released values. In contrast, our method does not use any handcrafted grasp heuristics.

\paragraph{Implementation Details} 
For our method, we use a pretrained ResNet18~\cite{he2016deep} backbone and TCC~\cite{Dwibedi2019} for reward learning. The goal-conditioned IDM is trained with SAC, and our implementation is built on the XIRL codebase~\cite{zakka2021xirl}. We adopt AVDC~\cite{Ko2024} as the video generation model due to its lightweight architecture. For the subgoal completion threshold $\delta$, we set $\delta=0.21$ for all Meta-World tasks, except faucet-open, for which we use $\delta=0.16$; and we set $\delta=0.25$ for all LIBERO tasks, except put-black-bowl-on-top-of-cabinet, for which we use $\delta=0.28$. To trigger the transition from Stage~\ref{sec:stage2} to Stage~\ref{sec:stage3}, we use the success rate as the criterion and set the threshold to $\Delta=0.8$. In the learned reward, we set $\alpha=-0.1$, $\beta=7.5$, and $\gamma=15$ in its formulation. For all baselines, we use the official code released by the original papers~\cite{Ko2024, Luo2025}. We do not use any handcrafted heuristics to mitigate hallucinations in the video generation model. All policies are trained and evaluated on a single RTX 4090 24GB GPU. The inference of the video generation model during the evaluation takes 6$\sim$7 seconds. 

\subsection{Meta-World Results}
For each Meta-World task, we collect 15 videos from a fixed camera view following \cite{Luo2025}, and use them to train both the video generation model and the goal-conditioned IDM via IRL. Table~\ref{tab:expriment_metaworld} summarizes the results. Overall, our work achieves the highest success rates on 4 out of 5 tasks and obtains the best overall performance.

\begin{table*}
  \vspace{5pt}
  \caption{We report success rates of 4 tasks in LIBERO Kitchen Scene. Each success rate is computed by rolling out 25 episodes (150 steps per episode).}
  \vspace{-6pt}
  \label{tab:expriment_libero_kitchen_scene1}
  \centering
  \begin{tabular}{@{}l
                  >{\centering\arraybackslash}p{0.13\linewidth}
                  >{\centering\arraybackslash}p{0.15\linewidth}
                  >{\centering\arraybackslash}p{0.15\linewidth}
                  >{\centering\arraybackslash}p{0.16\linewidth}
                  >{\centering\arraybackslash}p{0.10\linewidth}@{}}
    \toprule
    Method & open-microwave & open-top-drawer-of-cabinet & put-black-bowl-on-plate & put-black-bowl-on-top-of-cabinet & Overall \\
    \midrule
    AVDC~\cite{Ko2024} & 0.0\% & 0.0\% & 0.0\% & 0.0\% & 0.0\% \\
    AVDC w/ Replan~\cite{Ko2024} & 0.0\% & 0.0\% & 0.0\% & 0.0\% & 0.0\% \\
    Grounding V2A~\cite{Luo2025} & 12.0\% & 20.0\% & 0.0\% & 0.0\% & 8.0\% \\
    \midrule
    % \textbf{Ours w/o Finetune} & 80.0\% & 92.0\% & 52.0\% & \textbf{64.0\%} & 72.0\% \\
    \textbf{Ours} & \textbf{88.0\%} & \textbf{96.0\%} & \textbf{84.0\%} & \textbf{68.0\%} & \textbf{84.0\%} \\
    \bottomrule
  \end{tabular}
  \vspace{-15pt}
\end{table*}

% \begin{table*}
%   \caption{\textbf{LIBERO Results Kitchen Scene 7}.}
%   \label{tab:expriment_libero_kitchen_scene7}
%   \centering
%   \begin{tabular}{@{}lcccc@{}}
%     \toprule
%     Method & open-microwave & put-white-bowl-on-plate & put-white-bowl-to-right-of-plate & Overall \\
%     \midrule
%     % DP$^*$ & 0.0 & 0.0 & 0.0 & 0.0 \\
%     % GCDP$^*$ & 0.0 & 0.0 & 0.0 & 0.0 \\
%     AVDC & 0.0 & 0.0 & 0.0 & 0.0  \\
%     AVDC w/ Replan & 0.0 & 0.0 & 0.0 & 0.0  \\
%     Grounding V2A  & 12\% & 0.0 & 0.0 & 0.0 \\
%     \midrule
%     \textbf{Ours w/o Finetuning} & 80.0\% & Lei & Lei & Lei \\
%     \textbf{Ours} & 88.0\% & Lei & Lei & Lei \\
%     \bottomrule
%   \end{tabular}
% \end{table*}

A key observation is that prior video generation-based methods paired with inverse dynamics struggle on \emph{hammer} and \emph{assembly} as they require precise and nuanced interactions between the gripper and the object. Baselines implement handcrafted heuristics and grasp primitives for improvement, but still achieve much lower performance on precise manipulation compared to other tasks. In contrast, our method performs strongly on precise manipulation tasks, improving success rates by a large margin and highlighting the efficacy of learning an IDM through IRL.

\subsection{LIBERO Results}
For each LIBERO task, we collect 20 videos following \cite{Luo2025}, and use them to train both the video generation model and the goal-conditioned IDM via IRL. The results are reported in Table~\ref{tab:expriment_libero_kitchen_scene1}. Our method substantially outperforms the video generation-based baselines on all four tasks and achieves a large margin in overall success rate. % and a visualization of learned rewards throughout a successful episode is shown in Fig.~\ref{fig:viz_reward}

A notable observation is that the baseline methods transfer poorly to precise manipulation tasks in LIBERO, with AVDC and AVDC w/ Replan failing on all evaluated tasks and Grounding V2A achieving only limited success on the two opening tasks that do not require grasp behavior to succeed. In contrast, our method performs strongly on both non-grasping and grasping tasks, including \textit{put-black-bowl-on-plate} and \textit{put-black-bowl-on-top-of-cabinet}, which require accurate object interaction and placement. These results suggest that our IRL-based goal-conditioned IDM provides substantially more effective grounding for video generation-based planning in more challenging manipulation settings.

\subsection{Failure Analysis}
Failures in our evaluation fall into two categories: defective subgoal frames from the video generation model, and the IDM failing to reach a valid subgoal. We inspect the synthesized subgoals in failed episodes and observe no obvious hallucinations or physically implausible frames, suggesting that the dominant failure mode lies in the IDM rather than the video generation model. Notably, for grasping tasks, all failures occur in the grasping phase: the robot arm either moves its end-effector along an incorrect direction or fails to close the gripper securely on it.

\subsection{Why Reproduced Baselines Fail Critically }
We observe that the video generation-based baselines AVDC and Grounding V2A obtain 0.0\% success rates on several tasks when implemented using the released code but without access to task-specific heuristic values. Below, we analyze the underlying reasons for these failures in detail.
\paragraph{AVDC}
When transferring AVDC from MetaWorld to LIBERO, the policy struggles with tasks that require precise, part-level affordance. The action-extraction pipeline relies on object-level segmentation and point sampling to compute the transformation. As a result, the predicted action typically gravitates toward the geometric centroid of the broadly sampled area instead of the exact interaction point. For example, in \textit{open-top-drawer-of-cabinet}, the mask captures the entire drawer face instead of isolating the thin handle. Compounded by optical flow errors on these surfaces, the end-effector drifts toward task-irrelevant regions like the cabinet side, making it difficult to extract the precise affordances required for gripper-object interaction.
\paragraph{Grounding V2A} For the 4 zero-success cases of Grounding V2A across benchmarks, the robot arm still exhibits the intended coarse trajectory, moving toward the intended target rather than behaving randomly. However, the policy lacks the fine-grained control needed for task completion: the gripper cannot reliably establish the precise contact or grasp required for manipulation. For example, in \textit{put-black-bowl-on-plate} and \textit{put-black-bowl-on-top-of-cabinet}, we tune their heuristic gripper-height threshold for triggering the grasp primitive between 0.90 and 0.95, but the gripper either closes too early or never reaches the threshold. We attribute this limitation to the random-exploration mechanism in Grounding V2A, which makes it difficult to discover the precise actions required for success~\cite{Luo2025}.

% \begin{figure}[t]
%   \centering
%   \includegraphics[width=\linewidth]{reward_lb90_10.png}
%    \caption{Visualization of learned rewards throughout a successful episode.}
%    \label{fig:viz_reward}
% \end{figure}

\subsection{Improvement by Finetuning}
\begin{figure}[t]
  \centering
  \includegraphics[width=\linewidth]{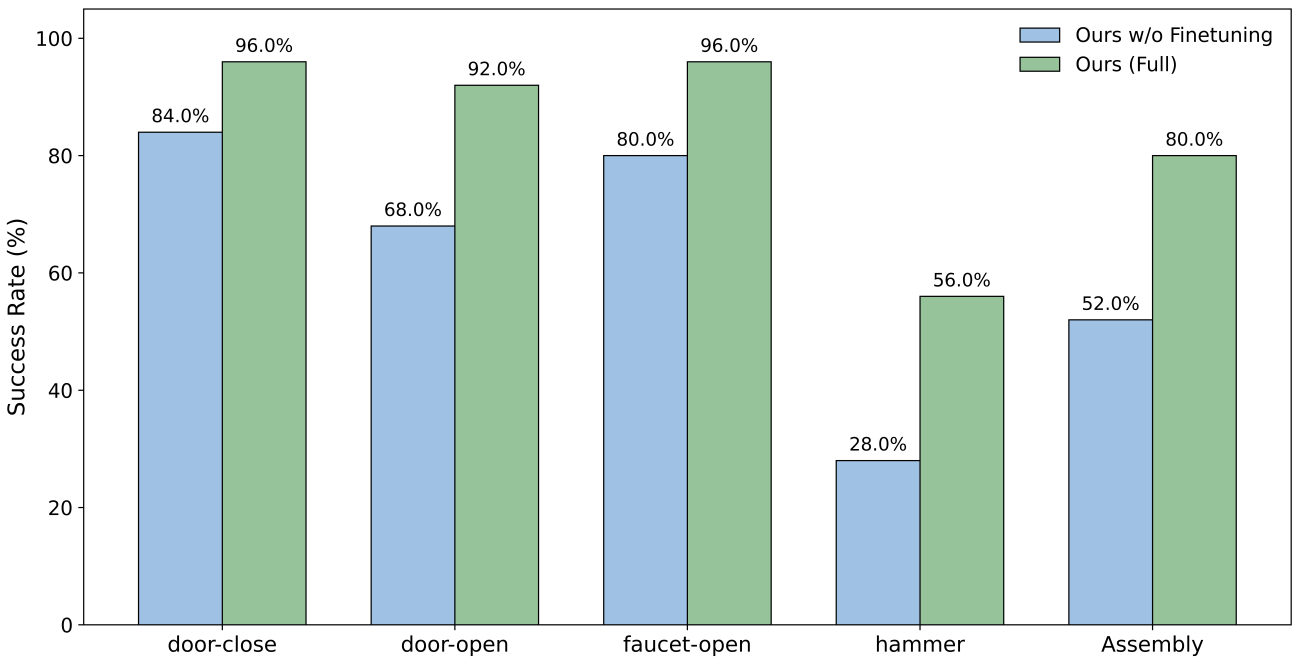}
  \vspace{-22pt}
   \caption{Performance with vs. without finetuning in Meta-World.}
   \label{fig:ablation_finetune}
   \vspace{-18pt}
\end{figure}

We further study the effect of the finetuning stage introduced in Section~\ref{sec:stage3}, where the goal-conditioned IDM is trained with subgoals synthesized by the video generation model. This stage is designed to reduce the mismatch between demonstration-sampled pseudo-subgoals and model-generated subgoals, as well as the domain gap between real images in videos and generated images. To quantify its impact, we compare policies trained with and without this finetuning stage. Figure~\ref{fig:ablation_finetune} shows that finetuning consistently improves performance across all five Meta-World tasks, with absolute gains in success rate ranging from 12\% to 28\%.

\subsection{Ablation Study} 
\noindent
{\bf Q:} Are milestone and sparse environment reward necessary?
In Stages~\ref{sec:stage2} and~\ref{sec:stage3}, we define the learned reward as $r_t = \alpha d + \beta\,\mathbf{1}_{\{d<\delta\}} + \gamma\,\mathbf{1}_{\{\text{success}\}}$. To evaluate the contribution of the milestone reward and the sparse environment reward, we conduct an ablation study on the \textit{door-open} task using three reward settings: (i) the distance-based dense reward only, (ii) the dense reward together with the milestone reward, and (iii) the full reward function. Each agent is trained for 250k environment steps without entering the finetuning stage.

As shown in Table~\ref{ablation:reward}, using only the distance-based dense reward fails to learn a successful policy. Adding the milestone reward substantially improves performance, indicating that intermediate progress signals are important for effective optimization. Incorporating the sparse environment reward further boosts the success rate, showing that the sparse task-completion signal provides useful additional supervision.

\begin{table}[t]
\vspace{5pt}
\caption{Ablation on learned reward formulation using \textit{door-open} task.}
\vspace{-6pt}
\label{ablation:reward}
\centering
\begin{tabular}{lccc}
\toprule
Reward Formulation & $\alpha d$ & $\alpha d + \beta\,\mathbf{1}_{\{d<\delta\}}$ & Full \\
\midrule
Success Rate & 0.0\% & 48.0\% & 68.0\% \\
\bottomrule
\end{tabular}
\vspace{-18pt}
\end{table}

\noindent
{\bf Q:} Is a tighter subgoal-switching threshold always beneficial? \\
One might expect that a smaller threshold $\delta$ for subgoal switching would improve performance by forcing the robot to reach each subgoal more accurately. However, our results show the opposite. We conduct this ablation on the \textit{put-black-bowl-on-top-of-cabinet} task in LIBERO before Stage~3. When the threshold is set to 0.25, the success rate is 48.0\%; when relaxed to 0.28, it increases to 64.0\%. We conjecture that the pretrained encoder provides imperfect reward signals for subgoal matching. Therefore, enforcing overly strict subgoal completion may hinder learning. Allowing the agent to approximately reach a subgoal before moving to the next one appears more effective.

\section{CONCLUSIONS}
To ground video generation-based robot planning to executable robot actions, we propose IRL4IDM, an IRL-based framework that learns an IDM without action labels or handcrafted grasping heuristics. By combining reward learning, pseudo-subgoal-conditioned online RL, and finetuning with model-synthesized subgoals, IRL4IDM substantially outperforms video generation-based baselines on Meta-World and LIBERO, especially on tasks requiring precise gripper-object interaction and grasping.

Our approach has several limitations: reward estimation depends on the quality of the learned visual representation, video generation models remain subject to hallucination, and we have not yet evaluated transfer to real robots or broader task distributions. Future work will extend the framework to longer-horizon manipulation tasks by improving the video generation model's ability to predict long-horizon future without quality degradation and building a richer set of primitive policies for reaching diverse subgoals.

\bibliographystyle{IEEEtran}
\bibliography{reference}

\addtolength{\textheight}{-12cm}   % This command serves to balance the column lengths

%%%%%%%%%%%%%%%%%%%%%%%%%%%%%%%%%%%%%%%%%%%%%%%%%%%%%%%%%%%%%%%%%%%%%%%%%%%%%%%%

%%%%%%%%%%%%%%%%%%%%%%%%%%%%%%%%%%%%%%%%%%%%%%%%%%%%%%%%%%%%%%%%%%%%%%%%%%%%%%%%

\end{document}